\documentclass[letterpaper,10pt,conference]{ieeeconf}
\IEEEoverridecommandlockouts
\usepackage[T1]{fontenc}
\usepackage[protrusion=false]{microtype}
\usepackage{graphicx}
\usepackage{amsmath,amssymb}
\usepackage[nocompress]{cite}
\usepackage{url}
\makeatletter
\let\NAT@parse\undefined
\makeatother
\usepackage[hidelinks]{hyperref}
\usepackage{booktabs}
\usepackage{placeins}

\title{\LARGE\bf
SuperDexGen: Generating Dexterous Manipulation Demonstrations from Egocentric Human Videos via Hand-Object Tracking and Contact-Guided Curriculum Learning
}

\author{%
Yixuan Li$^{1,2}$,
Huangrui Li$^{1,2}$,
Yongxin Liang$^{1,2}$,
Yuhui Chen$^{1,2}$,
Shengqian Chen$^{1,2}$,\\
Ziheng Wang$^{3}$,
Jian Su$^{3}$,
Haoran Li$^{1,2,\dagger}$,
and Dongbin Zhao$^{1,2}$%
\thanks{$^{1}$The State Key Laboratory of Multimodal Artificial Intelligence Systems, Institute of Automation, Chinese Academy of Sciences, Beijing, China.}%
\thanks{$^{2}$University of Chinese Academy of Sciences, Beijing, China.}%
\thanks{$^{3}$AGIBOT Innovation (Shanghai) Technology Co., Ltd., Shanghai, China.}%
\thanks{$^{\dagger}$Corresponding authors.}%
}

\hypersetup{%
  pdftitle={SuperDexGen: Generating Dexterous Manipulation Demonstrations from Egocentric Human Videos via Hand-Object Tracking and Contact-Guided Curriculum Learning},
  pdfauthor={Yixuan Li, Huangrui Li, Yongxin Liang, Yuhui Chen, Shengqian Chen, Ziheng Wang, Jian Su, Haoran Li, Dongbin Zhao},
  pdfsubject={SuperDexGen},
  pdfkeywords={Dexterous Manipulation, Egocentric Videos, Hand-Object Tracking, Curriculum Learning}}

\hypersetup{pdftitle={SuperDexGen: Generating Dexterous Manipulation Demonstrations from Egocentric Human Videos via Hand-Object Tracking and Contact-Guided Curriculum Learning},
  pdfauthor={},pdfsubject={},pdfkeywords={}}

\makeatletter
\newcommand{\paperfigure}[4][0.99]{%
  \begin{minipage}{\textwidth}
    \centering
    \includegraphics[width=#1\linewidth]{#2}
    \def\@captype{figure}%
    \caption{#3}
    \label{#4}
  \end{minipage}\par
}

\newcommand{\methodpagefigure}[3]{%
  \begin{figure*}[t]
    \paperfigure{#1}{#2}{#3}%
  \end{figure*}%
}
\makeatother

\IEEEaftertitletext{%
  \paperfigure[0.99]{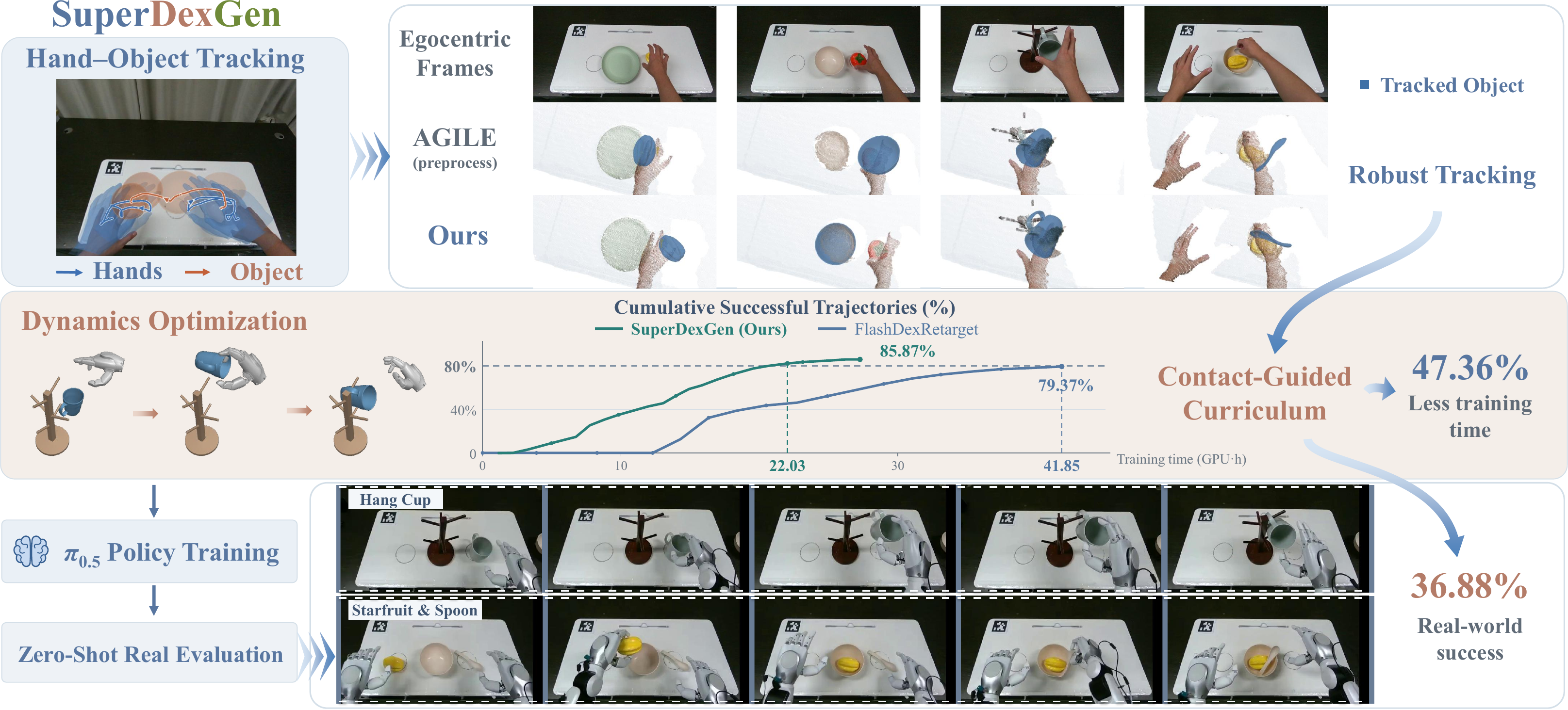}
    {\textbf{Overview of the SuperDexGen framework.}
    Egocentric human videos are transformed into robot demonstrations through occlusion-robust hand--object refinement and physics-based simulation. The generated data improves hand--object tracking over AGILE-preprocess~\cite{agile2026}, reduces average training GPU time by 47.36\% compared with FlashDexRetarget~\cite{flashdexretarget2026}, and enables zero-shot real-robot deployment with 36.88\% success across eight tasks.}
    {fig:pipline}%
  \vspace{2pt}%
}

\begin{document}
\bstctlcite{IEEEexample:BSTcontrol}
\maketitle
\thispagestyle{empty}
\pagestyle{empty}

\setlength{\abovedisplayskip}{3pt plus 1pt minus 1pt}
\setlength{\belowdisplayskip}{3pt plus 1pt minus 1pt}
\setlength{\abovedisplayshortskip}{3pt plus 1pt minus 1pt}
\setlength{\belowdisplayshortskip}{3pt plus 1pt minus 1pt}
\setlength{\jot}{2pt}

\begin{abstract}
Egocentric videos of human manipulation offer an accessible and diverse source of data for robot learning. 
However, unreliable hand--object references and the computational cost of physics-based optimization hinder efficient robot demonstration generation from human motions.
To address these challenges, we propose SuperDexGen, a demonstration-generation framework for dexterous manipulation with two components: occlusion-robust hand--object tracking refinement and efficient contact-guided dynamics optimization. 
The tracking refinement combines geometric alignment and occlusion-aware temporal completion to suppress pose drift and maintain temporally consistent hand--object trajectories.
The dynamics optimization combines contact-aware segmentation and reset optimization with a contact-guided unified curriculum that coordinates backward horizon expansion and performance-based assistance withdrawal to improve shared multi-reference training efficiency.
The generated demonstrations are used to fine-tune a $\pi_{0.5}$ policy, which is then evaluated on a real robot in a zero-shot setting.
Experiments show that SuperDexGen achieves higher hand--object IoU than AGILE-preprocess, reduces training GPU time per input reference by \textbf{47.36\%} compared with FlashDexRetarget, and achieves \textbf{36.88\%} zero-shot success across eight real-robot tasks. Project website: \href{https://superdexgen-project.pages.dev/}{https://superdexgen-project.pages.dev/}.
\end{abstract}


\section{INTRODUCTION}
\label{sec:introduction}

Egocentric videos of human manipulation capture diverse scenes, objects, and hand movements.
Since egocentric data are easy and inexpensive to capture, they can be collected at scale during everyday activities, providing a valuable resource for expanding the range of experiences available for embodied learning~\cite{ego4d2022}. 
These videos capture how humans manipulate objects, but they do not directly specify the actions that a target robot should execute.

Existing methods derive robot learning signals from human manipulation videos at three levels: visual representations, action cues, and robot-executable actions.
At the visual level, representation learning and video prediction capture transferable perceptual and temporal priors for scene and interaction understanding~\cite{vjepa22025,phoenix2026}.
However, these visual priors do not explicitly capture manipulation-related action cues in egocentric videos.
At the action level, methods infer latent actions from visual changes~\cite{lapa2024,liu2025bcvlr,wala2026} or directly estimate human hand motion~\cite{egoscale2026}.
Although these approaches provide richer action-level information, latent actions are not directly interpretable as robot controls, while estimated human motions still require embodiment-specific retargeting.
To mitigate this embodiment gap, a third line of work reconstructs hand--object interactions from human videos, adapts human motions to the target robot's embodiment, and refines their execution through simulation-based optimization~\cite{human2sim2robot2025,egoengine2026}.
By providing explicit robot-action supervision grounded in physical interactions, this approach offers more direct and actionable learning signals than visual representations or latent actions alone.

Despite these advantages, generating reliable robot demonstrations from human manipulation videos remains challenging due to two key factors: \textit{the quality of reconstructed hand--object references} and \textit{the efficiency of physics-based optimization}~\cite{chord2026}.
Severe occlusions may occur intermittently throughout a hand--object interaction, temporarily obscuring reliable visual evidence. 
Across these occluded intervals, tracking errors can accumulate and lead to substantial pose drift, distorting the reconstructed hand--object contact relationships~\cite{agile2026,c2dex2026}.
This drift can further render the reconstructed hand–object trajectory unusable as a reference for retargeting and physics-based optimization~\cite{egocpt2026}.
Even with reliable references, training a policy in simulation to execute retargeted motions across different demonstrations remains computationally demanding~\cite{spider2025}.
Given the difficulty of exploring contact-rich interactions and the varying complexity of different manipulation stages, contact guidance and curriculum learning facilitate policy optimization~\cite{c2dex2026, contrack2026}. 
Furthermore, shared training across references reuses interaction experience and reduces optimization costs~\cite{dexmachina2026,flashdexretarget2026}. 
However, variations in contact processes and learning progress make training schedule design challenging. 
In particular, how to coordinate backward expansion of execution horizons with per-reference, performance-based assistance withdrawal in shared multi-reference training remains underexplored.

To address these challenges, we propose \textbf{SuperDexGen}, a framework for generating robot-executable demonstrations from egocentric human videos. 
As illustrated in Fig.~\ref{fig:pipline}, the pipeline refines hand--object trajectories by combining visible-region RGB-D geometry with bidirectional observation anchors and sequence-level candidate selection. 
Observations after reappearance can revise earlier pose estimates, while palm-rotation consistency further constrains the inferred motion when the same hand maintains stable contact with the object at both ends of an occlusion.
The refined trajectories are retargeted to the target robot to generate a set of robot-specific reference trajectories, which are then optimized in simulation. 
During this optimization, contact transitions define curriculum stages, while physical prechecks and contact correction establish valid reset states. 
Within shared multi-reference training, backward horizon expansion is coordinated with per-reference assistance withdrawal.
Trajectories that pass simulation-based evaluation are then rendered into robot observations for downstream policy learning and real-robot deployment.
Our main contributions are:
\begin{enumerate}
    \item \textbf{Occlusion-Robust Hand--Object Tracking Refinement.}
    We combine visible-region RGB-D geometry alignment and occlusion-aware temporal completion to recover consistent hand--object trajectories.

    \item \textbf{A contact-guided unified curriculum.}
    For shared multi-reference dynamics optimization, we use contact transitions to define curriculum stages and coordinate backward expansion of complete trajectory suffixes with per-reference, performance-based assistance withdrawal.   
    
    \item \textbf{An efficient demonstration generation framework.}
    We integrate hand--object tracking refinement and contact-guided dynamics optimization into a unified framework for converting egocentric videos into robot-executable demonstrations.
    The framework reduces training GPU time per reference by 47.36\% compared with FlashDexRetarget~\cite{flashdexretarget2026}, while zero-shot real-robot deployment further validates the effectiveness of the generated demonstrations for dexterous manipulation.
    
\end{enumerate}

\methodpagefigure{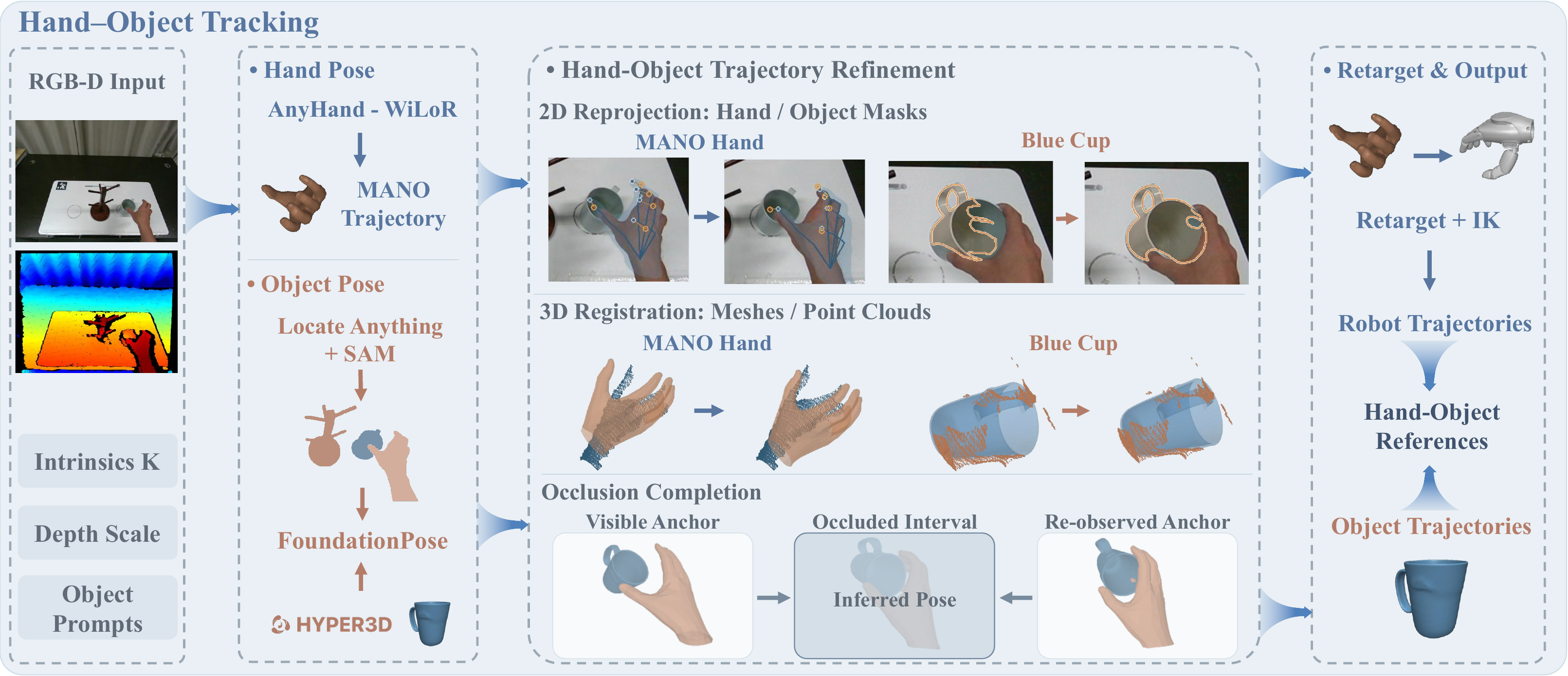}%
  {\textbf{Hand--object tracking.} RGB-D observations are used to reconstruct hand--object trajectories~\cite{anyhand2026, locateanything2026, foundationpose2024, sam22025, hyper3d2025,mano2017}, which are refined through geometric alignment and occlusion-aware temporal completion before being retargeted to the target robot.}%
  {fig:tracking}
\section{RELATED WORK}
\label{sec:related-works}

\subsection{Hand--Object Tracking and Retargeting with Egocentric Human Videos}

Given egocentric human videos as input, existing methods reconstruct and retarget hand--object interactions by exploiting visual, geometric, and contact constraints.
Monocular-video approaches reconstruct and retarget hand--object interactions, with contact-aware optimization further supporting single-video learning~\cite{doasido2026,egocpt2026}. 
Other methods incorporate generated object assets and contact-aware pose optimization, preserve object-side contact geometry, or align human--robot interaction mechanics through wrench-space guidance~\cite{agile2026,c2dex2026,chord2026}. 
These methods exploit complementary geometric and interaction constraints, yet severe occlusions can weaken visual evidence and destabilize contact estimation, allowing tracking errors to propagate across frames. 
This motivates more reliable trajectory refinement that jointly exploits visible observations, temporal evidence, and interaction constraints.

\subsection{Simulation-Based Robot Demonstration Generation}

Simulation provides a common platform for robot demonstration generation, with existing approaches broadly falling into three complementary directions.
The first focuses on \textit{demonstration augmentation}, expanding the scale and diversity of robot training data from limited demonstrations through simulation~\cite{mimicgen2023,dexmimicgen2024,skillmimicgen2024,cyberdemo2024}. 
The second explores \textit{human-interaction reconstruction}, deriving robot-aligned supervision from human videos and motions, including visual observations, executable actions, and tactile signals~\cite{human2sim2robot2025,egoengine2026,dexx2026}. 
Beyond demonstration diversity, efficient generation and use of simulated interaction data are also important~\cite{world4rl2026}.
The third addresses \textit{physics-based retargeting and optimization}, improving the physical feasibility and computational efficiency of robot trajectory generation~\cite{maniptrans2025,spider2025,flashdexretarget2026,gnr2026}. Agentic frameworks further automate simulation construction and policy development~\cite{dexagent2026,real2worlds2real2026}.
When generating robot demonstrations from egocentric human videos, reconstructed hand--object references serve as inputs to physics-based optimization, making reference quality and optimization efficiency critical to successful demonstration generation.
Our work addresses both through robust hand--object reference refinement and efficient physics-based optimization.

\subsection{Curriculum Learning in Dynamics Optimization}

Prior work improves physics-based policy optimization by scheduling assistance based on learning progress or task success~\cite{spider2025,contrack2026,dexmachina2026,efgcl2026}, and by progressively increasing task difficulty~\cite{dexsingrasp2026} or expanding execution horizons backward from physically valid reset states~\cite{gen2dex2026}.
Shared off-policy training further enables experience reuse across references~\cite{flashdexretarget2026}. Our approach differs by using contact transitions to define curriculum stages and coordinating backward horizon expansion with per-reference, performance-based assistance withdrawal in shared multi-reference training.

\section{METHODOLOGY}
\label{sec:methodology}



To efficiently and robustly convert egocentric videos into robot-executable demonstrations, we propose SuperDexGen, a unified framework integrating occlusion-robust hand--object tracking refinement, robot retargeting, and contact-guided dynamics optimization. 
As shown in Fig.~\ref{fig:pipline}, the framework refines hand--object trajectories reconstructed from egocentric RGB-D videos, retargets them to the target robot, and optimizes their physical feasibility before policy fine-tuning with simulation-rendered observations.

\subsection{Hand--Object Tracking}
\label{sec:tracking_refinement}

\methodpagefigure{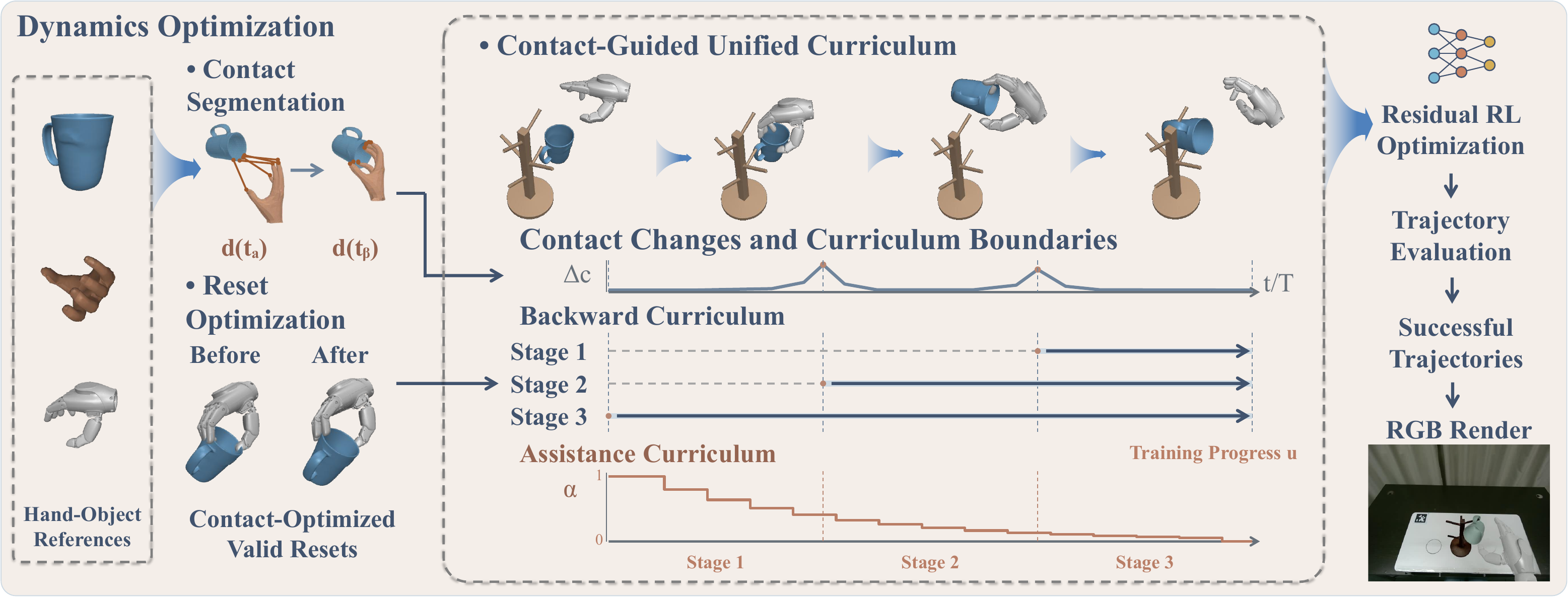}%
  {\textbf{Dynamics optimization.}  Contact transitions segment references into curriculum stages, and reset optimization establishes contact-valid initial states. A unified curriculum jointly expands the execution horizon backward and withdraws assistance. Successful trajectories are then paired with simulation-rendered observations composited onto the corresponding human-video backgrounds for policy learning.}%
  {fig:dynamics}

Fig.~\ref{fig:tracking} details the tracking module in Fig.~\ref{fig:pipline}.
Current RGB-D evidence refines visible poses, while bidirectional observation anchors constrain inference across occlusions to limit localization errors and temporal error propagation. 

\textbf{Hand Pose and Object Pose Preparation}. We initialize hand poses using AnyHand--WiLoR~\cite{anyhand2026,wilor2025}. For objects, we reconstruct CAD models from five RGB views using Hyper3D~\cite{hyper3d2025}. LocateAnything~\cite{locateanything2026} localizes the target objects, and SAM2~\cite{sam22025} generates their automatic segmentation masks. The reconstructed CAD models and masks are then fed into FoundationPose~\cite{foundationpose2024} to estimate initial object poses.

\textbf{\upshape 2D Reprojection and 3D Registration.}
Given the initialized MANO~\cite{mano2017} hand and object poses, together with the corresponding 2D segmentation masks, we refine their rigid poses through 2D reprojection and 3D registration. With the MANO~\cite{mano2017} configuration and scale fixed, we refine its rigid pose by
\begin{equation}
\label{eq:hand_refinement}
\begin{aligned}
\mathbf T_t^{\ell+1}
&=\operatorname*{arg\,min}_{\mathbf T\in SE(3)}E_{h,t}^{\ell}(\mathbf T),\\
E_{h,t}^{\ell}(\mathbf T)
&=\sum_{g\in\mathcal G}\sum_{m\in\mathcal C_{g,t}^{\ell}}
\widetilde w_{g,m}^{\ell}
\|\mathbf T\mathbf a_{g,m}-\mathbf b_{g,m}^{\ell}\|_2^2.
\end{aligned}
\end{equation}
Groups $\mathcal G$ combine depth keypoints, surface matches, image rays, and temporal/rotation priors; $\mathcal C_{g,t}^{\ell}$ denotes the corresponding valid constraints, and $\mathbf a,\mathbf b$ are source anchors and target points.
Image-ray targets back-project observed 2D keypoints at the current estimated depths, incorporating image alignment into the 3D residuals.
Group-normalized Huber weights yield iterative weighted SVD updates.
For object increments $\delta\boldsymbol\xi$, bounded registration minimizes
\begin{equation}
\label{eq:object_refinement}
\delta\boldsymbol\xi^\star
=\operatorname*{arg\,min}_{\delta\boldsymbol\xi\in\mathcal U_o}
\sum_{v\in\mathcal V_o}\Phi\bigl(\mathbf r_v(\delta\boldsymbol\xi)\bigr).
\end{equation}
Here, $\mathcal V_o=\{\mathrm{3D},\mathrm{mask},\mathrm{prior}\}$, $\Phi$ is the componentwise soft-$\ell_1$ penalty, and normalized residuals measure point-cloud--mesh alignment, projected mask distance, and pose increments.
Bounds $\mathcal U_o$ limit corrections; visible silhouettes and depth verify candidates.

\textbf{\upshape Occlusion Completion.}
As illustrated by the bottom row of Fig.~\ref{fig:tracking}, reliable observations on both sides anchor missing motion.
MINT~\cite{mint2026} provides temporally contextualized hand-motion estimates across occlusions.
We align predicted wrist translations to reliable observations at both gap endpoints; root and finger rotations use endpoint-corrected MINT~\cite{mint2026} predictions for long gaps and local pose interpolation for short gaps.
Confidence-weighted fitting downweights generated states.

Object anchors are identified from mask area and depth-normalized statistics, separating visibility from localization quality.
Registration, bidirectional tracking, and RGB-D propagation provide pose candidates.
For candidate sequence $\mathbf k$, dynamic programming minimizes
\begin{equation}
\label{eq:candidate_sequence}
\mathbf k^\star=\operatorname*{arg\,min}_{\mathbf k}
\left[\sum_{j=1}^{J}U_j+\lambda_{\mathrm{seq}}\sum_{j=2}^{J}V_j\right].
\end{equation}
Unary cost $U_j$ combines visible silhouette overlap, clipped depth error, and registration rank; $V_j$ measures center/rotation deviation from the preceding candidate's propagated pose, normalized by scales and frame gaps.
\textbf{Sequence-level selection allows observations after reappearance to revise earlier choices, suppressing error propagation.}
RGB-D features provide motion cues; palm rotation constrains motion only when both endpoints support stable contact with the same hand.
Centers interpolate linearly and rotations geodesically between anchors; one-sided pose holding is marked uncertain.
Aggregate observation scores verify weakly observed corrections.

\textbf{Retarget and output.} We retarget camera-frame MANO~\cite{mano2017} trajectories to a humanoid embodiment with an articulated waist, arms, and dexterous hands. 
Hand configurations are obtained through MCP-to-fingertip matching and FK refinement under joint-limit and temporal constraints. 
The fitted palm-root pose is transformed into the pelvis-base frame using calibrated camera extrinsics, and inverse kinematics (IK) generates the corresponding waist and arm joint references. 
The remaining joints are kept fixed during manipulation.

\subsection{Dynamics Optimization}
\label{sec:reverse_curriculum}

Fig.~\ref{fig:dynamics} details the dynamics optimization used for demonstration generation in Fig.~\ref{fig:pipline}.
References differ in contact timing and learning progress.
Within shared training, contact stages organize valid starting states, while backward horizon expansion and assistance withdrawal are combined per reference to adapt training difficulty.

\textbf{\upshape Contact Segmentation and Reset Optimization.} Distances between fingertips and objects $d_{i,t,h,f}$ define contact and its changes:
\begin{equation}
\label{eq:contact_stages}
\begin{aligned}
c_{i,t,h,f}
&=\max_{\delta\in\{-1,0,1\}}\mathbb I[d_{i,t+\delta,h,f}<\epsilon_c],\\
\Delta c_{i,t}
&=\frac{1}{|\mathcal H_i|}\sum_{h\in\mathcal H_i}
|\bar c_{i,t+w_i,h}-\bar c_{i,t-w_i,h}|.
\end{aligned}
\end{equation}
Here, $\epsilon_c=0.015\,\mathrm{m}$, $\bar c$ is the smoothed contacting-fingertip fraction, $\mathcal H_i$ contains active hands, and $w_i$ is a comparison half-window.
Up to four separated change peaks and frame zero define $b_{i,0}=T_i+1>\cdots>b_{i,K_i}=0$, with $K_i\le5$ stages over $T_i$ frames.
Per-hand statistics retain handover transitions without manual phase labels.

For frame-zero or necessary stage-boundary states failing physical prechecks, we jointly correct robot joints $\mathbf q$ and object increments $\boldsymbol\delta$:
\begin{equation}
\label{eq:contact_correction}
\begin{aligned}
\mathbf y_{h,f}(\boldsymbol\delta)
&=(1-w_{h,f})\mathbf f_{h,f}^{\mathrm{ref}}
+w_{h,f}\mathbf T_o(\boldsymbol\delta_o)\mathbf z_{h,f}^{o},\\
(\mathbf q^\star,\boldsymbol\delta^\star)
&=\operatorname*{arg\,min}_{(\mathbf q,\boldsymbol\delta)\in\mathcal F}
\bigl(E_{\mathrm{tip}}+\lambda_{\mathrm{pen}}E_{\mathrm{pen}}+E_{\mathrm{ref}}\bigr).
\end{aligned}
\end{equation}
Here, $\boldsymbol\delta$ collects one increment $\boldsymbol\delta_o=(\delta\mathbf p_o,\delta\boldsymbol\omega_o)$ per manipulated object, with $\mathbf p_o=\mathbf p_o^{\mathrm{ref}}+\delta\mathbf p_o$ and $\mathbf R_o=\mathbf R_o^{\mathrm{ref}}\operatorname{Exp}([\delta\boldsymbol\omega_o]_\times)$.
All three costs depend on $(\mathbf q,\boldsymbol\delta)$.
$E_{\mathrm{tip}}$ sums squared fingertip errors to $\mathbf y_{h,f}(\boldsymbol\delta)$; $w_{h,f}$ is the minimum of current contact and its short-future average.
Persistent contacts target object-local anchors $\mathbf z^o$ transformed by the corrected poses; released fingers retain reference targets.
$E_{\mathrm{pen}}$ penalizes SDF penetration and $E_{\mathrm{ref}}$ regularizes deviations with stronger object priors.
$\mathcal F$ enforces joint/action limits, local corrections, $\|\delta\mathbf p_o\|_2\le0.03\,\mathrm{m}$ and $\|\delta\boldsymbol\omega_o\|_2\le\pi/6$.
Both hands share one pose variable per object.
Corrected states enter the valid-reset cache after eight simulation steps; drift updates proposals when needed.
Assisted prechecks do not count as unassisted evaluation success.

\textbf{\upshape Contact-Guided Unified Curriculum Learning.}
Fig.~\ref{fig:dynamics} pairs backward suffix expansion with assistance withdrawal.
Reference $i$ maintains current stage $k_i$ and assistance level $\alpha_i$. Given its valid reset frames $\mathcal B_i$, we define the current-stage subset $\mathcal B_i^{k_i}=\{t\in\mathcal B_i:b_{i,k_i}\le t<b_{i,k_i-1}\}$ and sample
\begin{equation}
\label{eq:start_sampling}
t_0\sim
\begin{cases}
\operatorname{Uniform}(\mathcal B_i^{k_i}),&k_i<K_i,\\
\delta_0,&k_i=K_i,
\end{cases}
\end{equation}
where $\delta_0$ is a point mass at zero.
Every episode executes the complete suffix to $T_i$, with $\alpha_e$ set at reset to $\alpha_i$ or zero for an unassisted episode and held fixed to scale object PD force and torque.
The curriculum state update is
\begin{equation}
\label{eq:unified_curriculum}
\begin{aligned}
k_i&\leftarrow k_i+\mathbb I[\mathsf A_i],\\
\alpha_i&\leftarrow
\begin{cases}
\mathcal D(\alpha_i),&\mathsf W_i,\ \widehat s_i\ge0.8,\\
\alpha_i,&\text{otherwise}.
\end{cases}
\end{aligned}
\end{equation}
A nonfinal stage expands ($\mathsf A_i$) after frozen-policy unassisted suffix success or budget exhaustion, which alone does not imply mastery.
$\mathsf W_i$ denotes a ready window of completed training episodes at the current positive $\alpha_i$, with success rate $\widehat s_i$.
Decay $\mathcal D(\alpha)=0.8\alpha$ sets values below 0.05 to zero.
\textbf{Assistance and its performance-window statistics persist across expansion; performance-based withdrawal adapts independent control difficulty as the execution horizon grows.}
Withdrawal statistics reset after each checked performance window, and updates affect new episodes only.
Before frame-zero evaluation succeeds, unassisted episodes are sampled with probability 0.1; afterward, length-adjusted sampling targets half of interaction steps.
All frozen-policy evaluation episodes are executed with $\alpha_e=0$. 

\textbf{Residual RL optimization.}
Shared reference-conditioned FlashSAC~\cite{flashdexretarget2026} reuses experience across trajectories.
For $u_{t,j}\in[-1,1]$, waist/arm rotational residuals and normalized absolute finger targets are jointly defined by
\begin{equation}
\label{eq:joint_control}
\bar q_{t,j}^{\mathrm{cmd}}=
\begin{cases}
q_{t,j}^{\mathrm{ref}}+s_ju_{t,j},&j\in\mathcal J_{\mathrm{wa}},\\
q_j^{\min}+\dfrac{u_{t,j}+1}{2}\Delta q_j,&j\in\mathcal J_{\mathrm f},
\end{cases}
\end{equation}
where $s_j$ is the residual amplitude and $\Delta q_j=q_j^{\max}-q_j^{\min}$.
Targets are filtered and constrained.
Rewards combine object tracking, hand--object proximity, and failure penalties.

\subsection{Policy Training and Evaluation}
\label{sec:demonstration_learning}

RGB observations are generated by first inpainting the human hand--object foreground in the original real-scene images to obtain background images, and then compositing the corresponding-view foreground rendered in simulation onto these backgrounds, as illustrated by the \textbf{RGB Render} in Fig.~\ref{fig:dynamics}.
The resulting observations are paired with aligned proprioceptive states, applied joint commands, and task instructions to form demonstrations for fine-tuning $\pi_{0.5}$~\cite{pi052025}.
Evaluation uses real-robot execution, with no target-task real-robot demonstrations for fine-tuning.
\setcounter{dbltopnumber}{2}
\setcounter{topnumber}{2}
\setcounter{totalnumber}{4}
\renewcommand{\textfraction}{0.05}
\renewcommand{\dblfloatpagefraction}{0.65}
\setlength{\dblfloatsep}{3pt plus 1pt minus 1pt}
\setlength{\dbltextfloatsep}{4pt plus 1pt minus 1pt}
\setlength{\textfloatsep}{4pt plus 1pt minus 1pt}
\setlength{\floatsep}{4pt plus 1pt minus 1pt}
\setlength{\abovecaptionskip}{4pt}
\raggedbottom
\clubpenalty=10000
\widowpenalty=10000




\section{EXPERIMENTS}
\label{sec:experiments}

In this section, we conduct a comprehensive evaluation of SuperDexGen, focusing on three questions:
\textbf{(Q1)} Does hand--object refinement improve tracking reliability, and how does reference quality relate to downstream optimization? (Section~\ref{sec:exp_tracking})
\textbf{(Q2)} Does the contact-guided unified curriculum improve training efficiency, and which design contributes most within the evaluated budget? (Section~\ref{sec:exp_curriculum})
\textbf{(Q3)} Can the generated demonstrations fine-tune a policy for zero-shot deployment on the real robot? (Section~\ref{sec:exp_real})

\makeatletter
\let\ftype@table\ftype@figure
\makeatother
\setcounter{dbltopnumber}{3}
\setcounter{topnumber}{3}
\setcounter{totalnumber}{6}
\renewcommand{\topfraction}{0.95}
\renewcommand{\dbltopfraction}{0.95}
\renewcommand{\textfraction}{0.05}
\renewcommand{\floatpagefraction}{0.75}
\renewcommand{\dblfloatpagefraction}{0.75}


\begin{table}[!t]
\centering
\makeatletter
\long\def\@makecaption#1#2{%
  {\centering\normalfont\footnotesize
   #1:\enspace #2\par}%
  \vskip 3pt
}
\makeatother
\caption{Tracking quality on 160 trajectories / 960 annotated frames. IoU is in \%; $D_{95}$ is in mm.}
\label{tab:tracking_quality}
\footnotesize
\setlength{\tabcolsep}{3pt}
\renewcommand{\arraystretch}{1.0}
\begin{tabular*}{\columnwidth}{@{\extracolsep{\fill}}lcccc@{}}
\toprule
& \multicolumn{2}{c}{IoU $\uparrow$}
& \multicolumn{2}{c}{$D_{95}$ $\downarrow$}\\
\cmidrule(lr){2-3}\cmidrule(lr){4-5}
Method & Hand & Object & Hand & Object\\
\midrule
EgoInfinity~\cite{egoinfinity2026} & 59.06 & 28.22 & 59.78 & 60.56\\
AGILE-preprocess~\cite{agile2026}& 39.09 & 68.59 & 48.71 & 27.21\\
AnyHand--WiLoR+FP~\cite{anyhand2026, foundationpose2024} & 62.39 & 71.88 & 35.70 & 24.42\\
\textbf{SuperDexGen (Ours)}
& \textbf{66.23} & \textbf{79.59}
& \textbf{31.95} & \textbf{20.80}\\
\bottomrule
\end{tabular*}
\end{table}

\begin{table*}[!t]
\makeatletter
\long\def\@makecaption#1#2{%
  {\centering\normalfont\footnotesize
   #1:\enspace #2\par}%
  \vskip 3pt
}
\makeatother

\caption{Hand--object refinement ablation. Values are means and changes relative to the full method.}
\label{tab:tracking_ablation}

\footnotesize
\setlength{\tabcolsep}{3pt}
\renewcommand{\arraystretch}{1.0}

{\centering
\begin{tabular*}{\textwidth}{@{\extracolsep{\fill}}lccccc@{}}
\toprule
Variant
& \shortstack{Hand IoU $\uparrow$\\(\%; $\Delta$ pp)}
& \shortstack{Object IoU $\uparrow$\\(\%; $\Delta$ pp)}
& \shortstack{Hand $D_{95}$ $\downarrow$\\(mm; $\Delta$ mm)}
& \shortstack{Object $D_{95}$ $\downarrow$\\(mm; $\Delta$ mm)}
& \shortstack{Valid hand-depth coverage $\uparrow$\\(\%; $\Delta$ pp)}\\
\midrule
\textbf{Full method}
& \textbf{66.23 (---)}
& \textbf{79.59 (---)}
& \textbf{31.95 (---)}
& \textbf{20.80 (---)}
& \textbf{96.14 (---)}\\

w/o RGB-D alignment
& 59.58 ($\downarrow 6.656$)
& 65.65 ($\downarrow 13.93$)
& 64.38 ($\uparrow 32.42$)
& 24.93 ($\uparrow 4.130$)
& 92.32 ($\downarrow 3.824$)\\

w/o temporal/contact inference
& 51.22 ($\downarrow 15.01$)
& 71.70 ($\downarrow 7.885$)
& 32.28$^{\dagger}$ ($\uparrow 0.3661^{\dagger}$)
& 21.96 ($\uparrow 1.163$)
& 74.65 ($\downarrow 21.49$)\\
\bottomrule
\end{tabular*}\par
}

\vspace{2pt}
\noindent
\begin{minipage}{\textwidth}
\footnotesize
\raggedright
\setlength{\parindent}{0pt}
\emph{Notes:} Arrows indicate changes relative to the full method (percentage points for IoU and coverage, and millimeters for $D_{95}$); upward arrows indicate increased depth error. The temporal/contact inference ablation removes occlusion completion, RGB-D propagation, sequence-level selection, contact inference, and temporal filtering. Hand $D_{95}$ is computed over 160 trajectories for the full and no-alignment variants and 152 for the temporal/contact inference variant; $^{\dagger}$ denotes a paired comparison on the 152 common valid trajectories.
\end{minipage}
\end{table*}

\begin{figure*}[!t]
\centering
\includegraphics[
    width=0.90\textwidth,
    trim=0 3mm 0 0,
    clip
]{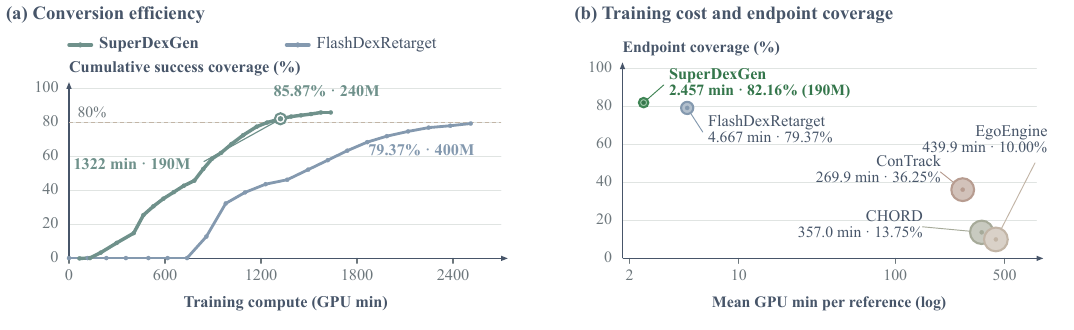}
\caption{\textbf{Dynamics optimization performance.} Curves show cumulative success coverage over training, while markers compare endpoint coverage against normalized training cost (GPU-minutes per input reference, log scale); marker area encodes logarithmically scaled training cost. \textbf{SuperDexGen} uses the same 190M checkpoint for both values (82.16\% coverage and 2.457 GPU-minutes per reference), whereas other methods use their reporting endpoints. ConTrack, CHORD, and EgoEngine use 80 references each, while FlashDexRetarget and SuperDexGen use all 538 references~\cite{contrack2026,chord2026,egoengine2026,flashdexretarget2026}.}
\label{fig:exp_dynamics_main}
\end{figure*}

\begin{table}[!t]
\centering
\makeatletter
\long\def\@makecaption#1#2{%
  {\centering\normalfont\footnotesize
   #1:\enspace #2\par}%
  \vskip 3pt
}
\makeatother
\caption{Downstream conversion on the same 458 references at
200M environment steps.}
\label{tab:downstream_tracking}
\footnotesize
\setlength{\tabcolsep}{3pt}
\renewcommand{\arraystretch}{1.0}
\begin{tabular*}{\columnwidth}{@{\extracolsep{\fill}}lccc@{}}
\toprule
Reference source & Training pool & Converted & Coverage (\%)\\
\midrule
AnyHand--WiLoR+FP~\cite{anyhand2026, foundationpose2024} & 458 & 171/458 & 37.34\\
\textbf{SuperDexGen (Ours)} & \textbf{538} & \textbf{374/458} & \textbf{81.66}\\
\bottomrule
\end{tabular*}
\end{table}

\begin{table}[!t]
\centering
\makeatletter
\long\def\@makecaption#1#2{%
  {\centering\normalfont\footnotesize
   #1:\enspace #2\par}%
  \vskip 3pt
}
\makeatother
\caption{Curriculum ablation at 200M environment steps on the same 538 references.}
\label{tab:dynamics_ablation}
\footnotesize
\setlength{\tabcolsep}{3pt}
\renewcommand{\arraystretch}{1.0}
\begin{tabular*}{\columnwidth}{@{\extracolsep{\fill}}lccc@{}}
\toprule
Variant & Converted & Coverage (\%) & $\Delta$ (pp)\\
\midrule
\textbf{SuperDexGen (Ours)}
& \textbf{449/538}
& \textbf{83.46}
& ---\\
w/o Reset Optimization
& 435/538
& 80.86
& $\downarrow 2.602$\\
Uniform Stage Boundaries
& 420/538
& 78.07
& $\downarrow 5.390$\\
w/o Backward Expansion
& 289/538
& 53.72
& $\downarrow 29.74$\\
\bottomrule
\end{tabular*}
\par\vspace{1pt}
\begin{minipage}{\columnwidth}
\footnotesize\emph{Notes:}
Coverage is cumulative over unique references.
Arrows indicate decreases from the full method in percentage
points (pp). Coverage and changes are rounded to four
significant digits.
\end{minipage}
\end{table}

\begin{figure*}[!t]
\centering
\includegraphics[
    width=\textwidth,
    trim=0 0 0 0,
    clip
]{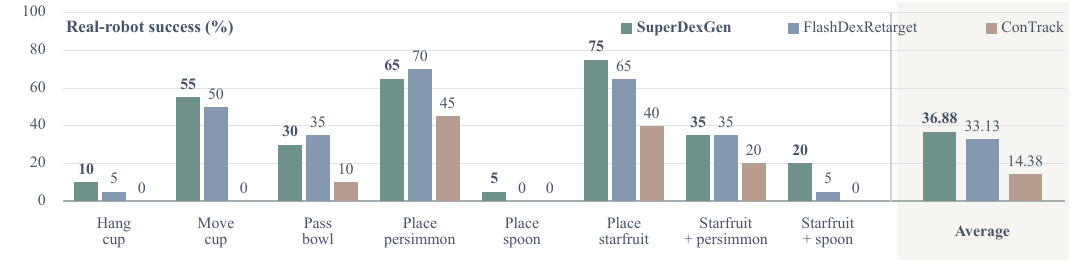}
 \caption{\textbf{Zero-shot real-robot transfer of $\pi_{0.5}$~\cite{pi052025} policies fine-tuned on simulation-generated demonstrations.} Pass bowl, Starfruit + persimmon, and Starfruit + spoon are bimanual tasks; the other five are unimanual. Each method~\cite{flashdexretarget2026, contrack2026} undergoes 20 trials per task.}
\label{fig:exp_real_transfer}
\end{figure*}

\subsection{Experimental Setup}
\label{sec:exp_setup}

We collect 538 human RGB-D demonstrations spanning eight tasks using a stationary Intel RealSense D455 at $640\times480$ resolution and $30\,\mathrm{Hz}$.
Tracking quality is evaluated on 160 complete trajectories, totaling 60,533 frames.
For each trajectory, the six frames with the lowest mean IoU across hand and object instances between the masks rendered by the AnyHand--WiLoR~\cite{wilor2025, anyhand2026} + FoundationPose~\cite{foundationpose2024} (AnyHand--WiLoR + FP) pipeline and the automatically generated instance masks from Locate Anything~\cite{locateanything2026} and SAM2~\cite{sam22025} are selected for manual annotation, yielding 960 evaluation frames.
All methods receive the same CAD geometry, RGB-D observations, camera intrinsics, and automatically generated instance masks; manual annotations are reserved exclusively for evaluation.


For dynamics optimization, we report cumulative success coverage, defined as the fraction of unique references with at least one successful complete, unassisted execution from frame zero.
SuperDexGen and FlashDexRetarget~\cite{flashdexretarget2026} are evaluated on all 538 references, while 10 references per task are randomly selected for ConTrack~\cite{contrack2026}, CHORD~\cite{chord2026}, and EgoEngine~\cite{egoengine2026} reproductions due to limited GPU resources.
Actuator gains, damping, and delays are identified to calibrate the simulation dynamics.
The resulting physical parameters are shared across all simulation experiments.
All experiments use PhysX~\cite{isaacsim2026} for physics simulation, with a simulation frequency of 240~Hz and a control frequency of 60~Hz to match the real robot.
All simulation training runs are conducted on NVIDIA A100 GPUs.
For a fair comparison of training efficiency, SuperDexGen and FlashDexRetarget~\cite{flashdexretarget2026} use the same 8,192 parallel environments and a 50M-transition replay buffer.
Other baseline configurations follow their respective original papers.

For real-robot evaluation, we deploy the policies on an AGIBOT A3 Ultra bimanual humanoid robot equipped with OmniHand dexterous hands.
The active manipulation system comprises 37 DoFs, including 7 DoFs per arm, 10 DoFs per hand, and 3 DoFs in the waist.
The pelvis remains fixed throughout evaluation, while all other body joints are kept stationary.
A stationary RealSense D455 camera provides single-view visual observations for policy inference.
An AprilTag is used solely to estimate the camera-to-pelvis-base extrinsic transformation.
Among ConTrack~\cite{contrack2026}, CHORD~\cite{chord2026}, and EgoEngine~\cite{egoengine2026}, we select the best-performing baseline based on cumulative success coverage in the resource-constrained simulation comparison and rerun it on all 538 references for real-robot evaluation. 
Thus, the three methods compared on the real robot—SuperDexGen, FlashDexRetarget~\cite{flashdexretarget2026}, and the selected baseline~\cite{contrack2026}—use the same full set of input references. 
Successfully converted simulation trajectories are used for full fine-tuning of $\pi_{0.5}$~\cite{pi052025} for 30,000 gradient steps per task. 
The policy takes generated single-view observations, task instructions, and proprioceptive states as inputs, with simulation-recorded robot actions as supervision. 
No target-task real-robot demonstrations are used for fine-tuning. 
Each method is evaluated over 20 trials per task across eight tasks, totaling 160 trials per method.

\subsection{Evaluation Metrics}
\label{sec:evaluation_metrics}

\noindent\textbf{Visual tracking metrics.} We report visible-mask IoU and the 95th-percentile depth residual ($D_{95}$). IoU measures the overlap between rendered and manually annotated visible masks. $D_{95}$ is computed as the 95th percentile of absolute rendered-to-observed depth residuals (in mm), pooled over valid, identity-matched visible pixels within each trajectory.

\noindent\textbf{Demonstration conversion metrics.}
Cumulative success coverage is the fraction of input references with at least one successful complete, unassisted execution from frame zero without resets.
Following the object-only tracking criterion of FlashDexRetarget~\cite{flashdexretarget2026}, success requires time-averaged object position and rotation errors of the worst-performing hand to be within 3~cm and 30$^\circ$, respectively.
Drops or non-finite states count as failures.

\noindent\textbf{Optimization efficiency metrics.}
Training GPU time is normalized by the number of input references and measured at the first checkpoint reaching 80\% coverage, or at the reporting endpoint if 80\% is not reached.

\subsection{Robust Hand--Object Refinement (Q1)}
\label{sec:exp_tracking}

\noindent\textbf{Reliable references through observation-based refinement.}
Table~\ref{tab:tracking_quality} compares the final references with adapted EgoInfinity~\cite{egoinfinity2026}, AGILE-preprocess~\cite{agile2026}, and an independently constructed AnyHand--WiLoR + FP~\cite{anyhand2026,foundationpose2024} pipeline.
This modular comparison pipeline combines existing pose estimators with depth alignment and fixed temporal smoothing.
SuperDexGen obtains the highest mean hand and object IoU and the lowest mean depth errors.
Relative to AnyHand--WiLoR + FP~\cite{anyhand2026,foundationpose2024}, object IoU increases by \textbf{7.71 percentage points}, while hand $D_{95}$ decreases by \textbf{10.50\%}, from 35.70 to 31.95\,mm.
Compared to AGILE preprocessing~\cite{agile2026}, object IoU improves by 11.00 points.
On the trajectories with valid hand depth for both methods, the hand-depth reduction is 16.52\,mm.
The top example in Fig.~\ref{fig:pipline} further qualitatively illustrates the robustness of SuperDexGen in maintaining consistent hand--object tracking under severe occlusion.

\noindent\textbf{Geometry alignment and temporal inference provide different benefits.}
Table~\ref{tab:tracking_ablation} compares SuperDexGen with SuperDexGen w/o RGB-D Alignment and SuperDexGen w/o Temporal/Contact Inference, each obtained by disabling the specified module group while retaining the remaining SuperDexGen pipeline.
For SuperDexGen w/o RGB-D Alignment, hand $D_{95}$ rises from 31.95 to 64.38\,mm.
For SuperDexGen w/o Temporal/Contact Inference, hand IoU drops from 66.23\% to 51.22\%, and valid hand depth coverage falls from 96.14\% to 74.65\%.
Although hand $D_{95}$ differs by only 0.37\,mm on jointly valid trajectories, the reductions in IoU and valid depth coverage indicate that removing temporal inference degrades tracking completeness and silhouette consistency.
These results highlight the complementary roles of geometric alignment and temporal inference: the former improves depth alignment, while the latter preserves tracking completeness and silhouette consistency.

\noindent\textbf{Refined references yield substantially higher downstream conversion coverage.}
We additionally compare the AnyHand--WiLoR + FP~\cite{anyhand2026,foundationpose2024} reference run with the current SuperDexGen run using the same stage-independent assistance scheduling and a 200M interaction cutoff.
Among the 538 original references, 80 are excluded from the AnyHand--WiLoR + FP~\cite{anyhand2026,foundationpose2024} run.
These references contain missing or invalid required hand or object predictions; the remaining 458 usable references form the common evaluation set for both runs.
Within this shared subset of references included in optimization in both runs, refined references yield 374 successful conversions, compared with 171 for AnyHand--WiLoR + FP~\cite{anyhand2026,foundationpose2024}, a difference of 203 references (44.32 percentage points; Table~\ref{tab:downstream_tracking}).
These results suggest that upstream reference quality is an important factor in downstream optimization success.
More reliable hand--object trajectories are associated with substantially higher conversion coverage.


\subsection{Contact-Guided Unified Curriculum (Q2)}
\label{sec:exp_curriculum}

\noindent\textbf{Efficient conversion through a shared curriculum.}
Fig.~\ref{fig:exp_dynamics_main} evaluates the contact-guided unified curriculum within shared multi-reference training.
SuperDexGen first exceeds 80\% cumulative coverage at 190M steps, converting 442/538 references (82.16\%) after 22.03 GPU-hours, which corresponds to 2.457 GPU-minutes per input reference.
At the designated 240M endpoint, cumulative coverage reaches \textbf{85.87\%} (462/538).
FlashDexRetarget~\cite{flashdexretarget2026} reaches 79.37\% (427/538) at 400M, using 41.85 GPU-hours or 4.667 GPU-minutes per input reference.
Under the stated endpoint accounting, SuperDexGen uses \textbf{47.36\% less training compute}.
The three single-reference reproductions~\cite{chord2026, contrack2026, egoengine2026} require substantially more compute on their different, 80-reference set (Fig.~\ref{fig:exp_dynamics_main}b).
These results support the efficiency of SuperDexGen's contact-guided curriculum in shared multi-reference training, with higher cumulative conversion coverage and lower training compute than other methods.

\noindent\textbf{Backward expansion has the largest observed effect.}
At 200M environment steps, the full method converts 449/538 references (83.46\%).
Removing backward expansion reduces coverage to 53.72\% (289/538), the largest drop of \textbf{29.74 percentage points} (Table~\ref{tab:dynamics_ablation}).
With backward expansion retained, replacing contact-guided boundaries with equally spaced boundaries yields 78.07\% coverage (420/538), a decrease of 5.39 percentage points.
Removing reset optimization gives 80.86\% coverage (435/538), a smaller decrease of 2.60 percentage points.
These results suggest that backward expansion provides the largest efficiency gain, while contact-guided segmentation and reset optimization further improve assisted, shared multi-reference FlashSAC optimization within the 200M budget.



\subsection{Generated Demonstrations for Zero-Shot Real-Robot Transfer (Q3)}
\label{sec:exp_real}

\noindent\textbf{Generated data supports direct real-robot deployment.}
SuperDexGen achieves \textbf{36.88\%} success (59/160), compared with 33.13\% (53/160) for FlashDexRetarget~\cite{flashdexretarget2026} and 14.38\% (23/160) for ConTrack~\cite{contrack2026} (Fig.~\ref{fig:exp_real_transfer}).
This corresponds to improvements of 3.75 and 22.50 percentage points over FlashDexRetarget~\cite{flashdexretarget2026} and ConTrack~\cite{contrack2026}, respectively.
SuperDexGen succeeds across all eight task categories, with its highest success rates on starfruit placement (75\%) and persimmon placement (65\%).
These results demonstrate the transferability of simulation-generated demonstrations across both single-arm and bimanual real-world manipulation tasks.

\section{CONCLUSION}
\label{sec:conclusions}

SuperDexGen generates robot-executable demonstrations from egocentric human videos through occlusion-robust hand--object refinement and contact-guided dynamics optimization. 
RGB-D registration and bidirectional temporal inference improve tracking completeness and reference reliability, while its unified curriculum combines contact-guided segmentation and reset optimization with backward horizon expansion and performance-based assistance withdrawal. 
Experiments further demonstrate improved hand--object tracking quality and reduced training GPU time, while zero-shot real-robot deployment validates the effectiveness of the generated demonstrations.
Despite its robustness and efficiency, the framework remains constrained by the quality and diversity of upstream human demonstrations. 
Generating more diverse and higher-quality robot demonstrations from human demonstrations remains a promising direction for future research.

\IEEEtriggeratref{0}
\FloatBarrier
\bibliographystyle{IEEEtran}
\bibliography{IEEEabrv,references}

@IEEEtranBSTCTL{IEEEexample:BSTcontrol,
  CTLuse_forced_etal = {yes},
  CTLmax_names_forced_etal = {6},
  CTLnames_show_etal = {1}
}

@article{ego4d2022,
  author       = {Kristen Grauman and
                  Andrew Westbury and
                  Eugene Byrne and
                  Vincent Cartillier and
                  Zachary Chavis and
                  Antonino Furnari and
                  Rohit Girdhar and
                  Jackson Hamburger and
                  Hao Jiang and
                  Devansh Kukreja and
                  Miao Liu and
                  Xingyu Liu and
                  Miguel Martin and
                  Tushar Nagarajan and
                  Ilija Radosavovic and
                  Santhosh Kumar Ramakrishnan and
                  Fiona Ryan and
                  Jayant Sharma and
                  Michael Wray and
                  Mengmeng Xu and
                  Eric Zhongcong Xu and
                  Chen Zhao and
                  Siddhant Bansal and
                  Dhruv Batra and
                  Sean Crane and
                  Tien Do and
                  Morrie Doulaty and
                  Akshay Erapalli and
                  Christoph Feichtenhofer and
                  Adriano Fragomeni and
                  Qichen Fu and
                  Abrham Gebreselasie and
                  Cristina Gonz{\'{a}}lez and
                  James Hillis and
                  Xuhua Huang and
                  Yifei Huang and
                  Wenqi Jia and
                  Weslie Khoo and
                  J{\'{a}}chym Kol{\'{a}}r and
                  Satwik Kottur and
                  Anurag Kumar and
                  Federico Landini and
                  Chao Li and
                  Yanghao Li and
                  Zhenqiang Li and
                  Karttikeya Mangalam and
                  Raghava Modhugu and
                  Jonathan Munro and
                  Tullie Murrell and
                  Takumi Nishiyasu and
                  Will Price and
                  Paola Ruiz Puentes and
                  Merey Ramazanova and
                  Leda Sari and
                  Kiran K. Somasundaram and
                  Audrey Southerland and
                  Yusuke Sugano and
                  Ruijie Tao and
                  Minh Vo and
                  Yuchen Wang and
                  Xindi Wu and
                  Takuma Yagi and
                  Ziwei Zhao and
                  Yunyi Zhu and
                  Pablo Arbel{\'{a}}ez and
                  David Crandall and
                  Dima Damen and
                  Giovanni Maria Farinella and
                  Christian Fuegen and
                  Bernard Ghanem and
                  Vamsi Krishna Ithapu and
                  C. V. Jawahar and
                  Hanbyul Joo and
                  Kris Kitani and
                  Haizhou Li and
                  Richard A. Newcombe and
                  Aude Oliva and
                  Hyun Soo Park and
                  James M. Rehg and
                  Yoichi Sato and
                  Jianbo Shi and
                  Mike Zheng Shou and
                  Antonio Torralba and
                  Lorenzo Torresani and
                  Mingfei Yan and
                  Jitendra Malik},
  title        = {Ego4D: Around the World in 3,600 Hours of Egocentric Video},
  journal      = {{IEEE} Trans. Pattern Anal. Mach. Intell.},
  volume       = {47},
  number       = {11},
  pages        = {9468--9509},
  year         = {2025},
  doi          = {10.1109/TPAMI.2024.3381075},
}

@article{vjepa22025,
  author = {
    Mido Assran and Adrien Bardes and David Fan and Quentin Garrido and
    Russell Howes and Mojtaba Komeili and Matthew J. Muckley and
    Ammar Rizvi and Claire Roberts and Koustuv Sinha and Artem Zholus and
    Sergio Arnaud and Abha Gejji and Ada Martin and
    Francois Robert Hogan and Daniel Dugas and Piotr Bojanowski and
    Vasil Khalidov and Patrick Labatut and Francisco Massa and
    Marc Szafraniec and Kapil Krishnakumar and Yong Li and Xiaodong Ma and
    Sarath Chandar and Franziska Meier and Yann LeCun and
    Michael Rabbat and Nicolas Ballas
  },
  title = {{V-JEPA} 2: Self-Supervised Video Models Enable Understanding,
           Prediction and Planning},
  journal = {CoRR},
  volume = {abs/2506.09985},
  year = {2025},
  doi = {10.48550/arXiv.2506.09985},
  eprint = {2506.09985},
  archivePrefix = {arXiv},
}

@inproceedings{lapa2024,
  author = {
    Seonghyeon Ye and Joel Jang and Byeongguk Jeon and Se June Joo and
    Jianwei Yang and Baolin Peng and Ajay Mandlekar and Reuben Tan and
    Yu-Wei Chao and Bill Yuchen Lin and Lars Liden and Kimin Lee and
    Jianfeng Gao and Luke Zettlemoyer and Dieter Fox and Minjoon Seo
  },
  title = {Latent Action Pretraining from Videos},
  booktitle = {Proceedings of the International Conference on
               Learning Representations (ICLR)},
  year = {2025},
}

@article{egoscale2026,
  author = {
    Ruijie Zheng and Dantong Niu and Yuqi Xie and Jing Wang and
    Mengda Xu and Yunfan Jiang and Fernando Casta{\~n}eda and
    Fengyuan Hu and You Liang Tan and Letian Fu and Trevor Darrell and
    Furong Huang and Yuke Zhu and Danfei Xu and Linxi Fan
  },
  title = {{EgoScale}: Scaling Dexterous Manipulation with Diverse
           Egocentric Human Data},
  journal = {CoRR},
  volume = {abs/2602.16710},
  year = {2026},
  doi = {10.48550/arXiv.2602.16710},
  eprint = {2602.16710},
  archivePrefix = {arXiv},
}

@inproceedings{human2sim2robot2025,
  author = {
    Tyler Ga Wei Lum and Olivia Y. Lee and Karen Liu and Jeannette Bohg
  },
  title = {Crossing the Human-Robot Embodiment Gap with Sim-to-Real
           {RL} using One Human Demonstration},
  booktitle = {Proceedings of the 9th Conference on Robot Learning},
  volume = {305},
  pages = {4418--4441},
  publisher = {PMLR},
  year = {2025},
}

@article{egoengine2026,
  author = {
    Yangcen Liu and Shuo Cheng and Xinchen Yin and Woo Chul Shin and
    Alfred Cueva and Yiran Yang and Zhenyang Chen and Chuye Zhang and
    Danfei Xu
  },
  title = {{EgoEngine}: From Egocentric Human Videos to High-Fidelity
           Dexterous Robot Demonstrations},
  journal = {CoRR},
  volume = {abs/2606.12604},
  year = {2026},
  doi = {10.48550/arXiv.2606.12604},
  eprint = {2606.12604},
  archivePrefix = {arXiv},
}

@article{egocpt2026,
  author = {
    Zhixin Sun and Kairui Shi and Tianao Ren and Ming Yang and
    Mark Cutkosky and James Jingxi Xu
  },
  title = {{EgoCPT}: Learning Dexterous Manipulation from a Single
           Ego-Centric Video with Contact-Aware Optimization},
  journal = {CoRR},
  volume = {abs/2610.17572},
  year = {2026},
  doi = {10.48550/arXiv.2610.17572},
  eprint = {2610.17572},
  archivePrefix = {arXiv},
}

@inproceedings{agile2026,
  author = {
    Jin{-}Chuan Shi and
                  Binhong Ye and
                  Tao Liu and
                  Xiaoyang Liu and
                  Yangjinhui Xu and
                  Junzhe He and
                  Zeju Li and
                  Hao Chen and
                  Chunhua Shen
  },
  title = {{AGILE}: Hand-object Interaction Reconstruction from Video
           via Agentic Generation},
  booktitle = {ACM SIGGRAPH Conference Papers},
  pages = {44:1--44:11},
  publisher = {Association for Computing Machinery},
  year = {2026},
  doi = {10.1145/3799902.3811134},
}

@inproceedings{dexmachina2026,
  author = {
    Zhao Mandi and Yifan Hou and Dieter Fox and Yashraj Narang and
    Ajay Mandlekar and Shuran Song
  },
  title = {{DexMachina}: Functional Retargeting for Bimanual
           Dexterous Manipulation},
  booktitle = {Proceedings of the 43rd International Conference
               on Machine Learning},
  volume = {306},
  pages = {86198--86213},
  publisher = {PMLR},
  year = {2026},
}

@article{flashdexretarget2026,
  author = {
    Kyungmin Lee and Sibeen Kim and Dongyoon Hwang and Yoonsang Oh and
    Donghu Kim and Youngdo Lee and I Made Aswin Nahrendra and
    Jaegul Choo and Hojoon Lee
  },
  title = {{FlashDexRetarget}: Accelerating Dexterous Manipulation
           Data Generation through Multi-Motion Retargeting},
  journal = {CoRR},
  volume = {abs/2610.01849},
  year = {2026},
  doi = {10.48550/arXiv.2610.01849},
  eprint = {2610.01849},
  archivePrefix = {arXiv},
}

@inproceedings{mimicgen2023,
  author = {
    Ajay Mandlekar and Soroush Nasiriany and Bowen Wen and
    Iretiayo Akinola and Yashraj Narang and Linxi Fan and
    Yuke Zhu and Dieter Fox
  },
  title = {{MimicGen}: A Data Generation System for Scalable Robot
           Learning using Human Demonstrations},
  booktitle = {Proceedings of the 7th Conference on Robot Learning},
  volume = {229},
  pages = {1820--1864},
  publisher = {PMLR},
  year = {2023},
}

@inproceedings{dexmimicgen2024,
  author = {
    Zhenyu Jiang and Yuqi Xie and Kevin Lin and Zhenjia Xu and
    Weikang Wan and Ajay Mandlekar and Linxi Jim Fan and Yuke Zhu
  },
  title = {{DexMimicGen}: Automated Data Generation for Bimanual
           Dexterous Manipulation via Imitation Learning},
  booktitle = {Proceedings of the IEEE International Conference on
               Robotics and Automation (ICRA)},
  pages = {16923--16930},
  publisher = {IEEE},
  year = {2025},
  doi = {10.1109/ICRA55743.2025.11127809},
}

@inproceedings{skillmimicgen2024,
  author = {
    Caelan Reed Garrett and Ajay Mandlekar and Bowen Wen and Dieter Fox
  },
  title = {{SkillMimicGen}: Automated Demonstration Generation for
           Efficient Skill Learning and Deployment},
  booktitle = {Proceedings of the 8th Conference on Robot Learning},
  volume = {270},
  pages = {2750--2790},
  publisher = {PMLR},
  year = {2025},
}

@inproceedings{cyberdemo2024,
  author = {
    Jun Wang and Yuzhe Qin and Kaiming Kuang and Yigit Korkmaz and
    Akhilan Gurumoorthy and Hao Su and Xiaolong Wang
  },
  title = {{CyberDemo}: Augmenting Simulated Human Demonstration for
           Real-World Dexterous Manipulation},
  booktitle = {Proceedings of the IEEE/CVF Conference on Computer
               Vision and Pattern Recognition (CVPR)},
  pages = {17952--17963},
  publisher = {IEEE},
  year = {2024},
  doi = {10.1109/CVPR52733.2024.01700},
}

@inproceedings{maniptrans2025,
  author = {
    Kailin Li and Puhao Li and Tengyu Liu and Yuyang Li and Siyuan Huang
  },
  title = {{ManipTrans}: Efficient Dexterous Bimanual Manipulation
           Transfer via Residual Learning},
  booktitle = {Proceedings of the IEEE/CVF Conference on Computer
               Vision and Pattern Recognition (CVPR)},
  pages = {6991--7003},
  publisher = {IEEE},
  year = {2025},
  doi = {10.1109/CVPR52734.2025.00656},
}

@inproceedings{spider2025,
  author    = {Chaoyi Pan and
                  Changhao Wang and
                  Haozhi Qi and
                  Julen Urain and
                  Zixi Liu and
                  Homanga Bharadhwaj and
                  Akash Sharma and
                  Tingfan Wu and
                  Guanya Shi and
                  Jitendra Malik and
                  Francois Robert Hogan},
  title     = {{SPIDER}: Scalable Physics-Informed DExterous Retargeting},
  booktitle = {Proc. IEEE/RSJ Int. Conf. Intell. Robots Syst. (IROS)},
  pages     = {8827--8834},
  year      = {2026},
  doi       = {10.1109/IROS61738.2026.11776456}
}

@article{doasido2026,
  author = {
    Bhawna Paliwal and Haritheja Etukuru and William Liang and
    Pieter Abbeel and Nur Muhammad (Mahi) Shafiullah and Jitendra Malik
  },
  title = {Do as I Do: Dexterous Manipulation Data from Everyday
           Human Videos},
  journal = {CoRR},
  volume = {abs/2606.19333},
  year = {2026},
  doi = {10.48550/arXiv.2606.19333},
  eprint = {2606.19333},
  archivePrefix = {arXiv},
}

@article{c2dex2026,
  author = {
    Jie Ren and Zhehao Jiang and Yinhong Yang and Haorui Jia and
    Han Jiang and Ben Li and Yao Yao and Cheng Lin and Qiu Shen and
    Zhenshan Bing and Xiao-Xiao Long and Xun Cao
  },
  title = {{C2Dex}: Contact-Consistent Reconstruction and Retargeting
           for Dexterous Manipulation from Monocular Video},
  journal = {CoRR},
  volume = {abs/2608.07045},
  year = {2026},
  doi = {10.48550/arXiv.2608.07045},
  eprint = {2608.07045},
  archivePrefix = {arXiv},
}

@article{chord2026,
  author = {
    Xinghao Zhu and
                  Zixi Liu and
                  Shalin Jain and
                  Chenran Li and
                  Milad Noori and
                  Huihua Zhao and
                  John Welsh and
                  Michael Andres Lin and
                  Wei Liu and
                  Tingwu Wang and
                  Xingye Da and
                  Zhengyi Luo and
                  Vishal Kulkarni and
                  Naema Bhatti and
                  Yuke Zhu and
                  Linxi Fan and
                  Bowen Wen and
                  Danfei Xu and
                  Soha Pouya and
                  Yan Chang
  },
  title = {Learning Dexterous Manipulation Using Contact Wrench
           Guidance From Human Demonstration},
  journal = {CoRR},
  volume = {abs/2607.00033},
  year = {2026},
  doi = {10.48550/arXiv.2607.00033},
  eprint = {2607.00033},
  archivePrefix = {arXiv},
}

@article{gen2dex2026,
  author = {
    Xiaowen Qiu and Yian Wang and Haoxiang You and Chuang Gan
  },
  title = {{Gen2Dex}: Learning Dexterous Manipulation from
           Simulation-Initialized Generated Video Demonstrations},
  journal = {arXiv preprint arXiv:2610.24392},
  year = {2026},
  doi = {10.48550/arXiv.2610.24392},
  eprint = {2610.24392},
  archivePrefix = {arXiv},
}

@article{dexx2026,
  author = {
    Ruoqu Chen and Feixiang Ruan and Liu Cao and Zihao Wang and
    Botian Xu and Shiqin Tong and Jiajun Liu and Mingzhi Pei and
    Chenyu Zhang and Wanli Xing and Kaifeng Zhang and Mengdi Xu
  },
  title = {{DEX-X}: Learning Visual-Tactile Dexterous Manipulation
           from Human Videos with Simulated Interaction},
  journal = {CoRR},
  volume = {abs/2609.07747},
  year = {2026},
  doi = {10.48550/arXiv.2609.07747},
  eprint = {2609.07747},
  archivePrefix = {arXiv}
}

@article{dexagent2026,
  author = {
    Youhui Wang and Yunzhu Li and Fei-Fei Li and
    Jiajun Wu and Huang Huang
  },
  title = {{DexAgent}: An Agentic {Human2Sim2Robot} Framework for
           Dexterous Manipulation with Self-Evolving Tool Library},
  journal = {CoRR},
  volume = {abs/2609.35318},
  year = {2026},
  doi = {10.48550/arXiv.2609.35318},
  eprint = {2609.35318},
  archivePrefix = {arXiv}
}

@article{gnr2026,
  author = {
    Dechen Gao and Yue Yang and Ben Abbatematteo and
    Nathan Godwin and Pengcheng Wang and Roger Boldu and
    Steven Man and Zhiyang Dou and Chuan Qin and
    Sho Nakagome and Eric Whitmire
  },
  title = {Generative Neural Retargeting for Human-to-Robot
           Dexterous Manipulation},
  journal = {CoRR},
  volume = {abs/2610.12440},
  year = {2026},
  doi = {10.48550/arXiv.2610.12440},
  eprint = {2610.12440},
  archivePrefix = {arXiv}
}

@article{phoenix2026,
  author = {
    Yupeng Zheng and Chaoyue Li and Linbo Wang and Xiang Li and
    Yuhang Zheng and Xiaotong Su and Songen Gu and Yichen Zhang and
    Zebin Xing and Shuai Tian and Jingxiang Guo and Jing Li and
    Zhiyong Zhao and Zhongpu Xia and Qichao Zhang and Haoran Li and
    Shuicheng Yan and Dongbin Zhao
  },
  title = {{Phoenix}: Learning Scene Structure Representations
           for Generalizable World-Action Models},
  journal = {CoRR},
  volume = {abs/2611.24938},
  year = {2026},
  eprint = {2611.24938},
  archivePrefix = {arXiv}
}

@inproceedings{liu2025bcvlr,
  author = {
    Xin Liu and Haoran Li and Dongbin Zhao
  },
  title = {Videos are Sample-Efficient Supervisions:
           Behavior Cloning from Videos via Latent Representations},
  booktitle = {Advances in Neural Information Processing Systems},
  volume = {38},
  year = {2025},
  doi = {10.52202/085713-5251}
}

@article{wala2026,
  author = {
    Jiahao Liu and Zhongpu Xia and Shuai Tian and Huangrui Li and
    Yuhang Zheng and Ning Ma and Xin Fu and Xiaotian Liu and
    Jing Li and Yixian Li and ShangQing Zhou and Zebin Xing and
    Linbo Wang and Chaoyue Li and Haoran Li and Dongbin Zhao
  },
  title = {{WALA}: Learning Executable Latent Actions from
           Action-Labeled Demonstrations and Action-Free Videos},
  journal = {CoRR},
  volume = {abs/2607.11397},
  year = {2026},
  eprint = {2607.11397},
  archivePrefix = {arXiv}
}

@article{anyhand2026,
  author = {
    Chen Si and Yulin Liu and Bo Ai and Jianwen Xie and
    Rolandos Alexandros Potamias and Chuanxia Zheng and Hao Su
  },
  title = {{AnyHand}: A Large-Scale Synthetic Dataset for {RGB(-D)} Hand Pose Estimation},
  journal = {CoRR},
  volume = {abs/2603.25726},
  year = {2026},
  doi = {10.48550/arXiv.2603.25726},
  eprint = {2603.25726},
  archivePrefix = {arXiv},
}

@inproceedings{wilor2025,
  author = {
    Rolandos Alexandros Potamias and Jinglei Zhang and
    Jiankang Deng and Stefanos Zafeiriou
  },
  title = {{WiLoR}: End-to-end 3D Hand Localization and Reconstruction in-the-wild},
  booktitle = {Proceedings of the IEEE/CVF Conference on Computer Vision and Pattern Recognition (CVPR)},
  pages = {12242--12254},
  publisher = {IEEE},
  year = {2025},
  doi = {10.1109/CVPR52734.2025.01143},
}

@inproceedings{foundationpose2024,
  author = {Bowen Wen and Wei Yang and Jan Kautz and Stan Birchfield},
  title = {FoundationPose: Unified 6D Pose Estimation and Tracking of Novel Objects},
  booktitle = {Proceedings of the IEEE/CVF Conference on Computer Vision and Pattern Recognition (CVPR)},
  pages = {17868--17879},
  publisher = {IEEE},
  year = {2024},
  doi = {10.1109/CVPR52733.2024.01692},
}

@inproceedings{sam22025,
  author = {
    Nikhila Ravi and Valentin Gabeur and Yuan{-}Ting Hu and
    Ronghang Hu and Chaitanya Ryali and Tengyu Ma and
    Haitham Khedr and Roman R{\"{a}}dle and Chlo{\'{e}} Rolland and
    Laura Gustafson and Eric Mintun and Junting Pan and
    Kalyan Vasudev Alwala and Nicolas Carion and Chao{-}Yuan Wu and
    Ross B. Girshick and Piotr Doll{\'{a}}r and Christoph Feichtenhofer
  },
  title = {{SAM} 2: Segment Anything in Images and Videos},
  booktitle = {The Thirteenth International Conference on Learning Representations ({ICLR} 2025)},
  year = {2025},
}

@inproceedings{locateanything2026,
  author = {
    Shihao Wang and Shilong Liu and Yuanguo Kuang and Xinyu Wei and
    Yangzhou Liu and Zhiqi Li and Yunze Man and Guo Chen and
    Andrew Tao and Guilin Liu and Jan Kautz and Lei Zhang and Zhiding Yu
  },
  title = {LocateAnything: Fast and High-Quality Vision-Language Grounding with Parallel Box Decoding},
  booktitle = {Computer Vision -- ECCV 2026},
  volume       = {17066},
  pages = {336--357},
  publisher = {Springer},
  year = {2026},
}

@article{hyper3d2025,
  author = {
    Jingyu Guo and Sensen Gao and Jia{-}Wang Bian and Wanhu Sun and
    Heliang Zheng and Rongfei Jia and Mingming Gong
  },
  title = {Hyper3D: Efficient 3D Representation via Hybrid Triplane and Octree Feature for Enhanced 3D Shape Variational Auto-Encoders},
  journal = {CoRR},
  volume = {abs/2503.10403},
  year = {2025},
  doi = {10.48550/arXiv.2503.10403},
  eprint = {2503.10403},
  archivePrefix = {arXiv},
}

@article{mint2026,
  author = {
    Zijie Zhu and Weiren Cai and Yizhou Wang and Zhenjie Yang and
    Yide Liu and Jiahao Chen and Guanqi He
  },
  title = {MINT: A Unified Model for World-Space Camera and Hand Motion Estimation from Scalable Egocentric Pipeline Supervision},
  journal = {CoRR},
  volume = {abs/2609.04958},
  year = {2026},
  doi = {10.48550/arXiv.2609.04958},
  eprint = {2609.04958},
  archivePrefix = {arXiv},
}

@article{pi052025,
  author = {
    Physical Intelligence and Kevin Black and Noah Brown and
    James Darpinian and Karan Dhabalia and Danny Driess and
    Adnan Esmail and Michael Equi and Chelsea Finn and Niccolo Fusai and
    Manuel Y. Galliker and Dibya Ghosh and Lachy Groom and Karol Hausman and
    Brian Ichter and Szymon Jakubczak and Tim Jones and Liyiming Ke and
    Devin LeBlanc and Sergey Levine and Adrian Li{-}Bell and
    Mohith Mothukuri and Suraj Nair and Karl Pertsch and Allen Z. Ren and
    Lucy Xiaoyang Shi and Laura Smith and Jost Tobias Springenberg and
    Kyle Stachowicz and James Tanner and Quan Vuong and Homer Walke and
    Anna Walling and Haohuan Wang and Lili Yu and Ury Zhilinsky
  },
  title = {$\pi_{0.5}$: A Vision-Language-Action Model with Open-World Generalization},
  journal = {CoRR},
  volume = {abs/2504.16054},
  year = {2025},
  doi = {10.48550/arXiv.2504.16054},
  eprint = {2504.16054},
  archivePrefix = {arXiv},
}

@inproceedings{contrack2026,
  author       = {Yutong Liang and
                  Quanquan Peng and
                  Ri{-}Zhao Qiu and
                  Xiaolong Wang},
  title        = {ConTrack: Constrained Hand Motion Tracking with Adaptive Trade-Off
                  Control},
  booktitle    = {Computer Vision -- ECCV 2026},
  volume       = {17042},
  pages        = {412--428},
  publisher = {Springer},
  year         = {2026},
  doi          = {10.1007/978-3-032-37422-6\_23},
}

@article{egoinfinity2026,
  author = {
    Gaotian Wang and Kejia Ren and Andrew S. Morgan and Yiting Chen and
    Howard H. Qian and Podshara Chanrungmaneekul and Kaiyu Hang
  },
  title = {{EgoInfinity}: A Web-Scale 4D Hand-Object Interaction Data Engine
           for Any-View Robot Retargeting and Video-to-Action Robot Learning},
  journal = {CoRR},
  volume = {abs/2606.17385},
  year = {2026},
  doi = {10.48550/arXiv.2606.17385},
  eprint = {2606.17385},
  archivePrefix = {arXiv},
}

@article{isaacsim2026,
  author = {
    Sicong Gao and Maurice Pagnucco and Tomasz Bednarz and Yang Song
  },
  title = {{NVIDIA} Isaac Sim: Enabling Scalable, GPU-Accelerated Simulation for Robotics},
  journal = {CoRR},
  volume = {abs/2606.03551},
  year = {2026},
  doi = {10.48550/arXiv.2606.03551},
  eprint = {2606.03551},
  archivePrefix = {arXiv},
}

@article{mano2017,
  title={Embodied Hands: Modeling and Capturing Hands and Bodies Together},
  author={Javier Romero and Dimitrios Tzionas and Michael J. Black},
  journal={ACM Transactions on Graphics},
  volume={36},
  number={6},
  pages={245:1--245:17},
  year={2017},
  doi={10.1145/3130800.3130883}
}

@article{real2worlds2real2026,
  author = {
    Jinzhong Gu and Jiakai Chen and Xinyi Cao and Yan Shen and
    Hangke Sui and Shutian Zheng and Xiang Xiao and Haoran Lu and
    Fan Xu and Lu Shi and Daochen Shi and Ruihua Zhang and
    Wei Zhan and Masayoshi Tomizuka and Ruihai Wu
  },
  title = {{Real2Worlds2Real}: Scaling Self-Improving Agentic
           Real2Sim2Real for Robot Manipulation},
  journal = {arXiv preprint arXiv:2611.31098},
  year = {2026},
  doi = {10.48550/arXiv.2611.31098},
  eprint = {2611.31098},
  archivePrefix = {arXiv}
}

@article{world4rl2026,
  author = {
    Zhennan Jiang and Kai Liu and Yuxing Qin and Shuai Tian and
  Yupeng Zheng and Mingcai Zhou and Zhengtao Zhang and
  Chao Yu and Haoran Li and Dongbin Zhao
  },
  title = {{World4RL}: Diffusion World Models for Policy Refinement
           With Reinforcement Learning for Robotic Manipulation},
  journal = {IEEE Robotics and Automation Letters},
  year = {2026},
  volume = {11},
  number = {10},
  pages = {12240--12247},
  doi = {10.1109/LRA.2026.3728345}
}

@article{dexsingrasp2026,
  author = {
    Lixin Xu and Zixuan Liu and Zhewei Gui and Jingxiang Guo and
    Zeyu Jiang and Tongzhou Zhang and Zhixuan Xu and
    Chongkai Gao and Lin Shao
  },
  title = {{DexSinGrasp}: Learning a Unified Policy for Dexterous
           Object Singulation and Grasping in Densely Cluttered Environments},
  journal = {IEEE Robotics and Automation Letters},
  year = {2026},
  volume = {11},
  number = {2},
  pages = {1346--1353},
  doi = {10.1109/LRA.2025.3641152}
}

@article{efgcl2026,
  author = {Keita Yoneda and Kento Kawaharazuka and Kei Okada},
  title = {{EFGCL}: Learning Dynamic Motion Through Spotting-Inspired
           External Force Guided Curriculum Learning},
  journal = {IEEE Robotics and Automation Letters},
  year = {2026},
  volume = {11},
  number = {5},
  pages = {5907--5913},
  doi = {10.1109/LRA.2026.3675955}
}
\end{document}